\documentclass[11pt,a4paper]{article}

\usepackage[top=12mm,bottom=12mm,left=30mm,right=30mm,head=12mm,includeheadfoot]{geometry}
\usepackage[utf8]{inputenc}
\usepackage{amsmath}
\usepackage{graphicx}
\graphicspath{{figures/}}
\usepackage{xcolor}
\usepackage{cite}
\usepackage[width=.90\textwidth]{caption}
\usepackage[nottoc,notlot,notlof]{tocbibind}
\usepackage{fancyhdr}
\usepackage{lineno}
\usepackage{hyperref}
\usepackage{doi}

\definecolor{titleblue}{HTML}{002B49}
\hypersetup{
    colorlinks,
    linkcolor={red!50!black},
    citecolor={blue!50!black},
    urlcolor={blue!80!black}
}

\IfFileExists{mathdesign.sty}{%
  \usepackage[bitstream-charter]{mathdesign}%
}{%
  \usepackage{charter}%
  \usepackage{amssymb}%
}
\usepackage{booktabs}
\usepackage{placeins}
\usepackage{makecell} 
\usepackage{xspace}
\usepackage{subcaption}
\usepackage[most]{tcolorbox}

\newtcolorbox{promptbox}[1]{%
  enhanced, breakable,
  colback=gray!5, colframe=gray!50, boxrule=0.5pt, arc=2pt,
  left=6pt, right=6pt, top=4pt, bottom=4pt,
  fonttitle=\small\sffamily\bfseries, coltitle=black, colbacktitle=gray!15,
  title={#1},
  fontupper=\small\ttfamily, before upper={\raggedright\setlength{\parskip}{0.5\baselineskip}},
}

\DeclareSymbolFont{usualmathcal}{OMS}{cmsy}{m}{n}
\DeclareSymbolFontAlphabet{\mathcal}{usualmathcal}

\fancypagestyle{plain}{
\fancyhf{}

\fancyfoot[C]{\textbf{\thepage}}
}

\begin{document}
\pagestyle{plain}
\begin{center}{\Large \textbf{\color{titleblue}{
A CUDA-centric fixed-radius nearest-neighbor implementation for point clouds
}}}\end{center}

\begin{center}\textbf{
Debu Antonio Ratnam \textsuperscript{1$\star$}
and Xiangyang Ju\textsuperscript{2$\dagger$}
}
\end{center}

\begin{center}
{\bf 1} University of California, Berkeley, CA, USA\\
{\bf 2} Lawrence Berkeley National Laboratory, Berkeley, CA, USA\\[3pt]

$\star$ \href{mailto:debu\_ratnam@berkeley.edu}{\small debu\_ratnam@berkeley.edu}
$\dagger$ \href{mailto:xju@lbl.gov}{\small xju@lbl.gov}
\end{center}

\section*{\color{titleblue}{Abstract}}
\boldmath\textbf{
Fixed-radius nearest-neighbor (FRNN) search is a basic operation in scientific computing and in
graph-based machine learning, where it builds the neighborhood graph that downstream models operate on.
Existing GPU implementations, such as the widely used uniform-grid FRNN library for PyTorch, are fast,
but their performance degrades as the dimension grows.
We present \texttt{libFRNN}, an exact, standalone C++/CUDA FRNN library that is substantially faster
than this baseline on point clouds with ten to thirty dimensions and a large cap on the number of
neighbors per point.
Its kernels were optimized with an AI-driven workflow described in a companion paper.
Here we describe the resulting implementation, including the application of a principal-axis
basis to the uniform grid:
a principal component analysis (PCA) rotation aligns the grid axes with the
highest-variance directions.
The rotation is used only to assign and prune grid cells, and distances are evaluated in the
original coordinates, so the output remains exact.
On simulated ATLAS Inner Tracker (ITk) events,
\texttt{libFRNN} builds identical graphs with a median speedup of $2.98\times$
(up to $3.5\times$) and reduces peak GPU memory by 44\%.
Disabling only the rotation makes it $1.43\times$ slower on these events and
1.3--1.6$\times$ slower on synthetic inputs with 12 to 32 dimensions and at
least $5\times10^5$ points.
On isotropic or uniform data, where no direction dominates, the rotation does
not help; at 24 dimensions both grid libraries then scan nearly all points, and
\texttt{libFRNN} is up to $1.2\times$ slower than the original library at
$10^5$ points and 1.2--1.8$\times$ faster at larger point counts.
Below about $10^4$ points a tiled brute force is faster than either grid library.
\texttt{libFRNN} can replace the original library in the graph-construction step of tracking pipelines based on graph neural networks (GNNs).
}

\vspace{\baselineskip}

\section{Introduction}
\label{sec:intro}

For points $x_i\in\mathbb{R}^D$, fixed-radius nearest-neighbor search finds
all reference points $x_j$ within a radius $r$ of each query point $x_i$:
\begin{equation}
  \mathcal{N}_r(i)=\{j:\lVert x_i-x_j\rVert_2\leq r\},
\end{equation}
optionally keeping only the $K$ nearest neighbors of each query.
Other distance metrics are possible, but the Euclidean metric is the most common.
Whereas $k$-nearest-neighbor search returns a fixed number of neighbors, FRNN returns
a variable number per query, optionally capped at $K$.  The radius
fixes a physical or learned length scale, and the
degree varies with local density.  A brute-force all-pairs implementation costs
$O(N^2D)$.  Uniform grids, cell lists, trees, and spatial sorting reduce the
candidate set and often give near-linear empirical scaling when cell occupancy is
bounded, although the worst case remains quadratic.

FRNN search appears in many areas of science.  Molecular and colloidal
simulations use cutoff radii to construct interaction or Verlet lists
\cite{howard2016molecular}.  In smoothed particle hydrodynamics, neighbor-list
construction is a performance-critical step, and uniform-grid and Verlet-list
GPU implementations are standard \cite{winkler2018sph}.  In learned point-cloud
models, radius or ``ball'' queries define metric neighborhoods from which
local features are aggregated, as in PointNet++ \cite{qi2017pointnetpp}.
GPU grid searches also have a long history in interactive particle and fluid
simulation \cite{hoetzlein2014frnn}.

\subsection{Related work}
\label{sec:related}

The fixed-radius problem is one of the oldest in computational geometry.  The
cell technique, which bins the points on a uniform grid with a pitch comparable
to $r$ and inspects only the cell of a query and its immediate neighbors,
originates with Levinthal's molecular model-building
system~\cite{levinthal1966molecular}.  Bentley surveyed cell, projection, and
$k$-d tree methods~\cite{bentley1975survey} and proved linear expected time for
the cell method under uniform density~\cite{bentley1977complexity}; later work
improved the worst case in the plane~\cite{bentley1979plane,chazelle1983improved}.

Grid-based methods degrade with dimension.  A cell list pays off only when the number of occupied
cells exceeds the $3^D$ cells visited per query, so its advantage
over brute force decays exponentially in $D$.  In the degenerate case where all
points fall in one cell, the method reduces to the $N(N-1)/2$
comparisons it was meant to avoid.  Our target workload has at least
ten dimensions.

On GPUs, regular, coalesced memory access can make brute force competitive
despite its $O(N^2)$ work~\cite{garcia2008knngpu}.  Green's \emph{CUDA
Particles}~\cite{green2012particles} established the sort-based uniform-grid
formulation of radius search, and Hoetzlein~\cite{hoetzlein2014frnn} improved
it with counting sort and atomics.  Most GPU FRNN libraries, including the one
benchmarked here, implement this algorithm.  Alternatives include
octrees~\cite{behley2015octree}, grids with periodic
boundaries~\cite{chalela2021grispy}, ray-tracing
hardware~\cite{zhu2022rtnn}, and space-filling-curve
octrees~\cite{sfc2026octree}.  When exact results are not required,
locality-sensitive hashing scales better in high dimensions at the cost of
guaranteed completeness~\cite{indyk1998lsh,huang2015qalsh}, and it has been used
in particle-tracking architectures~\cite{miao2024hept}.  We target exact search.
In GNN pipelines the most widely used radius search is \texttt{radius\_graph}
of PyTorch Geometric~\cite{fey2019pyg}, which for $D>3$ is a brute-force CUDA
kernel.

Aligning space partitions with the principal axes of the data is a classical
idea in tree-based search.  Sproull split $k$-d trees along principal
axes~\cite{sproull1991kdtree}, McNames built a principal-axis search
tree~\cite{mcnames2001pat}, and randomized $k$-d forests in PCA-rotated
coordinates are standard in approximate search~\cite{silpaanan2008kdtrees,muja2009flann}.
PCA and random-projection trees adapt to the intrinsic dimension of the
data~\cite{dasgupta2008rptrees,verma2009adaptive}, and GPU similarity-search
libraries such as FAISS offer PCA as a pre-transform~\cite{johnson2019faiss}.
To our knowledge, using a single global PCA basis only to choose the axes of a
uniform GPU grid for exact fixed-radius search, with distances still evaluated
in the original frame, has not been described before.

Our starting point is Xue's FRNN implementation~\cite{xue2020frnn,xue2020slides},
a uniform-grid CUDA kernel in the Hoetzlein lineage with a
\texttt{pytorch3d}-compatible interface.  Xue
reports $12$--$30\times$ speedups over \texttt{pytorch3d}'s $k$-nearest-neighbor
operator and recommends brute force below roughly $10^4$ points.  The design
notes observe that fixed-radius search has lower thread divergence than $k$-NN
and is more robust to variation in point density, and that the search radius
should be an integer multiple of the grid spacing.
An earlier release of \texttt{libFRNN}~\cite{libfrnn2026}, on which the
AI-driven workflow of the companion paper operated~\cite{juGoalpersistentCoding2026}, rewrote Xue's
implementation in C++ but kept the PyTorch dependency, the host-side
synchronization, and the array-of-structures memory layout.

\subsection{FRNN in ExaTrkX particle tracking}

FRNN builds the candidate graph in the ExaTrkX graph neural network (GNN)
pipeline for charged-particle tracking~\cite{ju2021exatrkx}.
A learned embedding network maps detector measurements (space points)
into a Euclidean latent space in which measurements from the same particle
trajectory lie close together.
The candidate graph then connects latent-space points within a
chosen radius.

Ref.~\cite{ju2021exatrkx} reported $2.2\pm0.3$~s GPU inference per TrackML
event, close-to-linear dependence on the number of space points, and identified
graph creation and filtering as principal optimization targets.
A dedicated acceleration study of the Exa.TrkX pipeline
\cite{lazar2022exatrkxacceleration} reduced total inference from roughly
$15$~s to $0.7$~s per event, a factor of about $21$, by combining
cuGraph for connected components, automatic mixed precision,
and Xue's FRNN for graph building.  The kernel studied here is therefore on
the critical path of a production reconstruction chain.
Other work targets lower latency on reconfigurable hardware
\cite{elabd2022fpgagnn} or applies similar methods in other experiments
\cite{gluex2025geometricgnn}.  Ref.~\cite{thais2022gnnhep} reviews graph
neural networks in particle physics more broadly.

\subsection{Contribution and outline}

This paper presents \texttt{libFRNN}, an exact, standalone C++/CUDA FRNN
library for inputs with ten to thirty dimensions and a large cap on the number
of neighbors per point.  Its kernels
were optimized with the AI-driven workflow of a companion paper.  The AI agent
chose all optimizations described here except the PCA-based grid formation and
the kernel-level use of \texttt{\_\_ldg()} and \texttt{\_\_restrict\_\_},
which were chosen by the human authors.  Here we
describe the resulting implementation, apply a PCA-based choice of grid
axes that leaves the output exact, and evaluate both against the original FRNN,
PyTorch Geometric, and brute force.
Section~\ref{sec:orig-frnn} describes the original FRNN.
Section~\ref{sec:libfrnn} describes the interface of \texttt{libFRNN} and its
differences from the original FRNN, quantified by a leave-one-out ablation.
Section~\ref{sec:benchmarks} compares the libraries on simulated ATLAS ITk
events and in a synthetic scaling study over the number of points and the
dimension, with the detailed tables in Appendix~\ref{app:scaling}, and adds
further baselines and control inputs on which the method loses.
Section~\ref{sec:conclusion} summarizes the results and their limits.

\section{The original FRNN}
\label{sec:orig-frnn}
We refer to Xue's FRNN implementation~\cite{xue2020frnn} as the original
FRNN.  It uses a uniform-grid pipeline related to Hoetzlein's counting-sort
method~\cite{hoetzlein2014frnn}.

\paragraph{Grid.}
The grid is a uniform lattice of cubical cells over the axis-aligned bounding
box of the reference points.  Only the first $d=\min(D,3)$ coordinates are
gridded, so $d=3$ for all $D\geq3$.  The cell edge length is
$\delta=\max(r/2,\,\max_a E_a/R_{\max})$, where $E_a$ is the extent of the box
along axis $a$ and $R_{\max}=64$ caps the number of cells per axis for $d=3$.
The cell size is thus set by the radius, unless the extent forces larger cells.

\paragraph{Pipeline.}
Each reference point is assigned a flat cell index, and cell occupancy is
counted with atomic increments.  An exclusive Blelloch scan
\cite{blelloch1990prefix} turns the counts into cell offsets, and a counting
sort places the points of each cell in one contiguous block; queries are binned
and reordered in the same way.  One CUDA thread then handles each query: it
visits every cell in the box $[q-r,\,q+r]$, up to five cells per axis (125 in
3D), computes the squared distance in all $D$ coordinates to each point in
those cells, and keeps those within $r$.  The box contains the search ball but
also its corners, so many visited cells cannot contain neighbors.

\paragraph{Design choices relevant to \texttt{libFRNN}.}
For $D>3$, the grid filters candidates in three dimensions only, and every
candidate in the visited cells is evaluated in all $D$ dimensions.  Points,
including the cell-sorted copies, are stored as an array of structures, with
the $D$ coordinates of each point contiguous.  The neighbor
container appends candidates until it holds $K$; afterwards a closer candidate
replaces the current farthest entry, found by an $O(K)$ rescan, and the row is
bubble-sorted once at the end ($O(K^2)$).  The public call accepts batched
PyTorch tensors and returns padded dense distance and index tensors of shape
$[B,N,K]$, which ties the library to PyTorch and allocates memory for $K$
neighbors per point regardless of the actual degree.  The repository notes
that high dimension, large $K$, same-set queries, and a standalone C++
implementation were not fully optimized~\cite{xue2020frnn}.

\section{Optimization in \texttt{libFRNN}}
\label{sec:libfrnn}

\texttt{libFRNN} is an exact, standalone C++/CUDA library,
with an optional Python binding distributed as \texttt{frnn\_cuda}.

\subsection{Interface and output representation}

The native API provides synchronous host, device-resident, and asynchronous
stream-aware entry points.  A reusable workspace separates allocation from
steady-state device execution.  The Python binding exposes a
small synchronous NumPy interface: contiguous \texttt{float32} arrays are
copied to the GPU and compact \texttt{int64} edge pairs are copied back.
An optional PyTorch adapter, \texttt{frnn\_cuda.torch.build\_edges}, accepts
CUDA tensors and returns the edge list as a CUDA tensor, so the data stay on the
device; it synchronizes once to read the edge count and allocates a fresh
workspace on each call.  The ITk benchmarks below use this adapter.
Same-set calls can emit directed edges or one unique undirected orientation,
and self-edges can be excluded.  Radius membership is inclusive, and the
top-$K$ neighbor set is selected deterministically by squared distance, with
ties broken by target index.  Edges are grouped by source, but the order of
targets within a source is not guaranteed.

It differs most from the original FRNN in the output.
While the original FRNN returns two dense $[B,N,K]$ tensors
containing neighbor indices and distances,
\texttt{libFRNN}'s Python interface outputs a compact NumPy edge set of shape
$[2,N_{\mathrm{edges}}]$,
with source and target indices stored in the first and second rows, respectively.

\subsection{Differences from the original PyTorch FRNN}
\label{sec:differences}

Both implementations search a uniform grid, but \texttt{libFRNN} changes grid
construction, memory layout, candidate selection, and output handling.
Table~\ref{tab:loo} quantifies the main changes with a leave-one-out ablation:
each change is removed from v2.0 on its own, and the latency is compared with
that of the full v2.0 on each of the 50 ITk events of
Section~\ref{sec:itk-results}.  The ablation ran on an A100-SXM4-40GB through
the PyTorch adapter, with two repeats per variant; the median difference between
repeats was 2.2\%.  Every variant produced edge sets identical to those of the
original FRNN on every event.  The 12D development event used while optimizing
the kernels (271,663 points) is not one of the 50 events.  The percentages
quoted below for individual changes are the gains measured on the development
event at the point where each change was introduced.

\begin{table}[htbp]
\centering
\caption{Leave-one-out ablation on the 50 ITk events.  Each row removes
one change from v2.0; the ratio is the latency of the variant divided by that of
v2.0 on the same event, so values above one mean the change helps.}
\label{tab:loo}
\begin{tabular}{lccc}
\toprule
Removed from v2.0 & Median & IQR & Range \\
\midrule
PCA-selected grid axes (identity rotation) & $1.43\times$ & 1.37--1.46 & 1.30--1.52 \\
Early rejection by dimension reordering    & $1.21\times$ & 1.16--1.26 & 1.07--1.33 \\
Structure-of-arrays layout (AoS instead)   & $1.00\times$ & 0.96--1.04 & 0.91--1.14 \\
Hybrid selection $\to$ insertion only      & $1.11\times$ & 1.08--1.15 & 0.98--1.21 \\
Hybrid selection $\to$ heap only           & $1.01\times$ & 0.97--1.03 & 0.88--1.08 \\
\bottomrule
\end{tabular}
\end{table}
\FloatBarrier

\paragraph{PCA-selected grid axes.}
For $D>4$, the original FRNN grids the first three coordinates, whereas
\texttt{libFRNN} grids four axes aligned with the highest-variance directions
found by principal component analysis (PCA).  Because the PCA basis is an
orthogonal rotation, Euclidean distances are preserved, and partial squared
distances over a subset of axes are lower bounds on the full squared distance.
For each query, the grid search considers cells near the query in these four
coordinates.  A cell can be skipped when its minimum distance from the query in
the gridded coordinates exceeds the search radius: its points cannot be within
the radius in the full space.  Aligning the grid with high-variance directions
can place points that are far apart into different cells, allowing more cells and
their points to be ruled out before individual distance calculations.  This
benefit depends on the data distribution and the radius.  PCA is used only to
build the grid and does not reduce the dimensionality: every surviving
candidate is still evaluated in all $D$ dimensions.

\begin{figure}[htbp]
\centering
\includegraphics[width=0.85\linewidth]{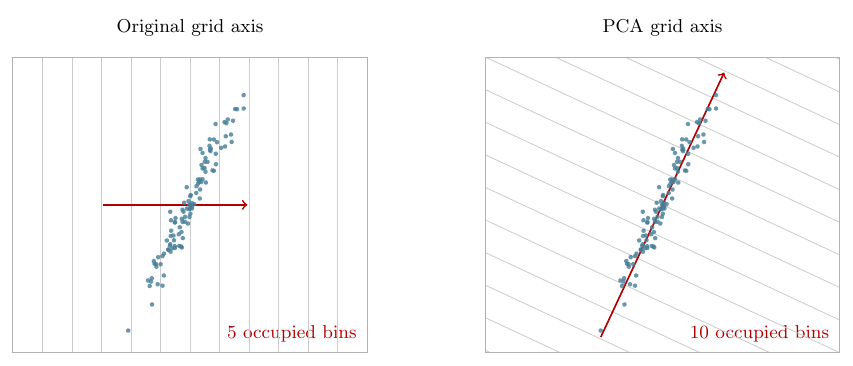}
\caption{Illustrative two-dimensional synthetic point cloud partitioned along
one selected grid axis (red arrow), with the number of occupied bins shown.
The original axis (left) captures little
of the cloud's variation; the principal axis (right) separates points into more
bins.  For a query, bins whose minimum separation along the selected axis exceeds
the radius can be skipped without checking their points individually.  The
points and their pairwise distances are unchanged.  The actual implementation
grids four axes for $D>4$.\label{fig:pca-grid}}
\end{figure}

Figure~\ref{fig:pca-grid} illustrates the alignment in two dimensions.

\begin{figure}[htbp]
\centering
\includegraphics[width=0.6\linewidth]{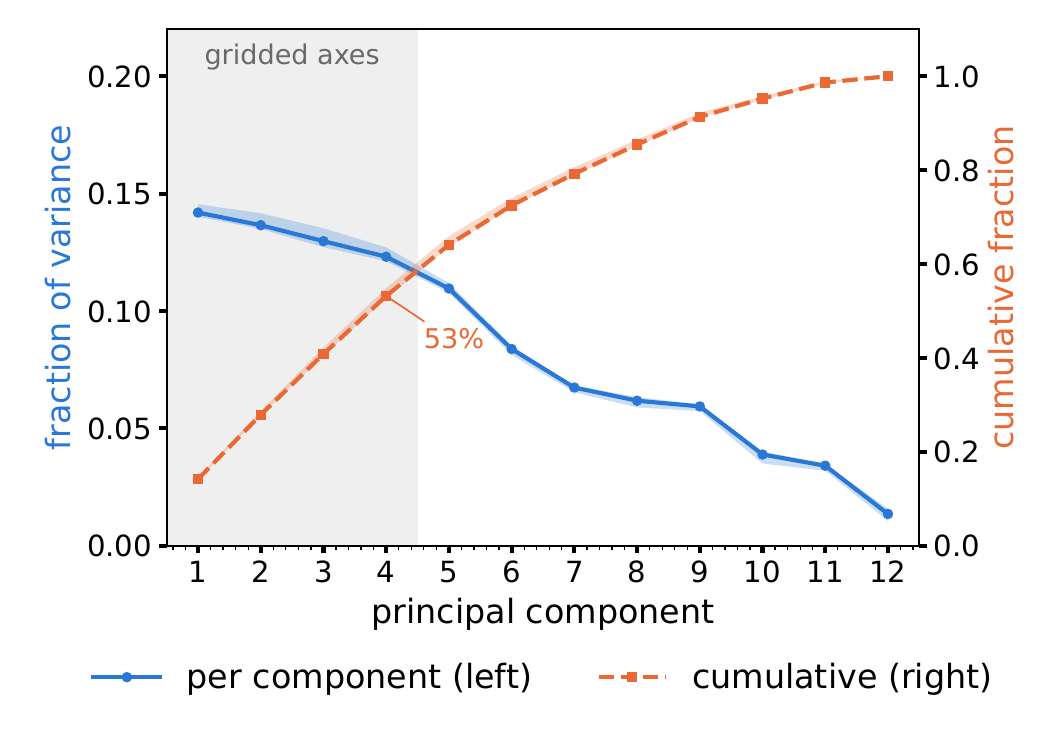}
\caption{PCA eigenvalue spectrum of the 12-dimensional ITk embedding: fraction of
the variance per principal component (left axis) and cumulative fraction (right
axis), median over the 50 events with the full range shaded.  The top four
components (gray band), which \texttt{libFRNN} grids, carry 53\% of the
variance.\label{fig:spectrum}}
\end{figure}

The basis is fit on every call from the reference points: one pass accumulates
the covariance with double-precision accumulators, and a single-thread Jacobi
solver on the device computes the eigenvectors; queries are rotated with the
same basis.  This cost is inside every timed region reported here and is about
1.3~ms at $D=12$ and 6.4~ms at $D=24$.  The spectrum of the ITk embedding is
flat (Fig.~\ref{fig:spectrum}): the top four principal components carry 53\% of
the variance (52.7--54.9\% across the 50 events), against 35\% for the first
four raw coordinates.  The rotation therefore helps because it puts more of the
variance on the gridded axes, not because the data are low-dimensional.  It was
the largest single gain on the development event (from 117.8~ms to 80.9~ms, a
$31.3\%$ latency reduction), and removing it is the largest loss in
Table~\ref{tab:loo}.

\emph{Exactness.}  Distances are never accepted in the rotated frame.  The
rotated coordinates are used only to assign points to cells, to select the cell
range of each query, and to prune cell bounding boxes; the cell-sorted copy of
the reference points holds the original coordinates, and the final distance is
the same \texttt{float32} sum over the original axes as without rotation.  A
rotated coordinate $\sum_i R_{oi}(x_i-\mu_i)$ with unit-norm rows carries a
roundoff of at most $(D+1)u\lVert x-\mu\rVert_2$, with $u=2^{-24}$.  Cell
ranges and cell-gap tests are therefore widened by
$\tau=2(D+2)u\max_j\lVert x_j-\mu\rVert_2$, which covers the error of both the
query and the reference point, in addition to the relative margin of $2^{-16}$
that covers the grid arithmetic itself.  No point within the radius can then be
pruned, so the output is exact by construction.
Below $2\times10^4$ reference points the fixed cost of the fit exceeds any gain
in pruning, and the rotation is skipped.

\paragraph{Dimension padding.}
Inputs with $D>4$ are padded with zero coordinates to the next multiple of
four, $D'=4\lceil D/4\rceil$, and searched by a kernel compiled for $D'$
($D'=8,12,\ldots,32$).  The compile-time dimension lets the kernel keep the
query in registers and unroll the distance loop, so no input dimension falls
back to a generic loop.  The padded coordinates are zero in both the query and
the reference points and add exact zeros to the distance sum, so the result is
bit-identical to an unpadded evaluation.  On ITk-like inputs at $N=10^5$,
the latency grows smoothly from $D=5$ to 32, and the edge sets for every $D$
in this range are identical to those of an unpadded build.

\paragraph{Early rejection by dimension reordering.}
For $D>4$ the kernels first evaluate the original
coordinate dimensions 4 through $D-1$ as an early-rejection filter, and the
partial distance is compared with the radius before the remaining dimensions
are read.  Distances of surviving candidates are then recomputed in canonical
order over all dimensions, so that set membership and top-$K$ selection match
an exact \texttt{float32} evaluation.  On the 12D
development workload, this reordering reduced the latency by 19.3\%, and
removing it slows v2.0 by $1.21\times$ on the ITk events (Table~\ref{tab:loo}).
The squared threshold of the screen is enlarged by a factor $1+2^{-16}$.  Both
partial sums have at most 32 nonnegative terms, each with relative error at most
$\gamma_{32}\approx2^{-19}$, so the screen cannot change set membership.  The
screen reads the original coordinates.  Screening on the rotated axes 4 through
$D-1$ instead rejects more candidates (92\% of grid survivors in the first
group, against 67\%, on five events), but it needs a second cell-sorted copy of
the coordinates and was 4.5\% slower on the ITk events, so it was not
adopted.

\paragraph{Structure-of-arrays layout.}
For $D>4$, same-set reference points are reordered from an array-of-structures
to a structure-of-arrays layout, so that values of one dimension are contiguous
and adjacent threads read adjacent memory.  This reduced the latency by 8.1\%
when it was introduced, but it is neutral in the final configuration: an
array-of-structures build with the same screening code is as fast
(Table~\ref{tab:loo}).

\paragraph{Hybrid insertion and heap selection.}
Small candidate lists are kept sorted by ordered insertion, and when $K\geq64$
the list switches to a heap after 24 accepted neighbors.  Sparse or small-$K$
queries thus avoid heap overhead, while dense, large-$K$ queries avoid the
quadratic shifting cost of insertion.  This reduced the latency by 6.7\%
when it was introduced.  In the final configuration on the ITk events a plain
heap is as fast, and insertion alone is 11\% slower (Table~\ref{tab:loo}).

\paragraph{Compact output and exact allocation.}
\texttt{libFRNN} uses exclusive prefix sums from the CUDA UnBound (CUB) library
to scan cell occupancy and per-query edge counts.  This gives exact output
offsets and the total edge count, so the compact edge list is allocated exactly
rather than as dense $[B,N,K]$ index and distance tensors.  The effect is mainly
on memory: on the ITk events, peak GPU memory falls by almost half
(Section~\ref{sec:itk-results}).  Only the final edge list is compact:
neighbor selection still uses an internal dense workspace of $O(NK)$ neighbor
distances and indices, $Q\cdot K\cdot8$~bytes for $Q$ queries.  At the median
ITk event this is 2.6~GB, about 90\% of the peak memory of \texttt{libFRNN}.
The saving therefore comes from avoiding dense public
outputs and overallocated edge buffers, not from removing all dense
intermediate storage.  Chunking this workspace over queries would reduce the
peak further.

\paragraph{Smaller differences.}
The number of grid axes adapts to the input: $D\leq3$ uses $D$ axes, $D=4$
uses three, and $D>4$ uses four, compared with a fixed three in the original
implementation.  Grids have up to 128 cells per axis under an adjustable cap on
the total cell count.  At the kernel level, read-only structure-of-arrays
coordinate loads use \texttt{\_\_ldg()} to route heavy read-only traffic through
the read-only cache and thereby avoid polluting the L1 cache.  The
\texttt{\_\_restrict\_\_} qualifiers tell the compiler that the pointers do not
alias, allowing it to avoid redundant loads from memory and keep intermediate
values primarily in registers.  The cell size is derived from the radius,
the spatial extent, and the cell capacity rather than from the radius alone.  Cell bounding
boxes additionally prune four-dimensional corner cells that cannot intersect
the query sphere.  Not every change helped: a five-dimensional grid and a
warp-cooperative search were both slower and were not adopted.

\paragraph{Algorithm dispatch.}
An automatic dispatcher chooses between the grid and an exact brute-force
kernel in which one thread scans all reference points for each query.  It
selects brute force when $Q\,N\,D\,\lceil K/8\rceil\leq2\times10^6$.  With
$K=1000$ and $D=12$ this holds only for $N\lesssim36$, so the dispatcher
selected the grid in every run reported here.

We next evaluate the full library on 50 ITk events and on synthetic inputs.

\section{Benchmarks}
\label{sec:benchmarks}
We benchmarked the original FRNN and two releases of \texttt{libFRNN}, v1.0 and v2.0,
on simulated ATLAS ITk events (Section~\ref{sec:itk-results})
and on controlled synthetic inputs (Section~\ref{sec:scaling}).
The release v2.0 adds the PCA-based rotation for grid formation together with
dimension padding, and further kernel optimizations.

\subsection{Simulated ITk events study}
\label{sec:itk-results}
We compared \texttt{libFRNN} with the original FRNN implementation in the metric-learning stage of the GNN4ITk track-reconstruction pipeline.
The two libraries ran side by side in a single Python-backend model on NVIDIA Triton Inference Server 2.46.0
(container release 24.05, PyTorch 2.3, CUDA 12.4), with one model instance on one NVIDIA A100 GPU.
For each event, the metric-learning network maps 37 features per space point to a 12-dimensional embedding.
Both libraries received the same contiguous \texttt{float32} embedding tensor and built the radius graph with $r=0.12$
and at most 1000 neighbors per point.  \texttt{libFRNN} was called through its PyTorch adapter, so its latency
includes allocating the per-call workspace.

Both \texttt{libFRNN} versions produced edge sets identical
to those of the original FRNN on all 50 events,
which contain 8.9 to 25.0 million directed edges.

Latency is the wall-clock time of edge construction alone, bracketed by CUDA device synchronization;
it excludes the embedding inference and data transfer. The dataset consists of 50
simulated $t\bar{t}$ events at $\mu=200$ in the ITk geometry,
sent by the ATLAS Athena client, with 267,000 to 455,000 space points per event (median 337,000).
Each \texttt{libFRNN} release ran in a separate server session over the same events.
We discarded the first request of each session as CUDA warm-up, which leaves 49 timed events.
The original FRNN was timed in both sessions; its per-event latencies agreed closely (median ratio 0.996),
and we report their per-event mean.  Peak GPU memory was recorded in a separate, untimed pass.
It is the memory each library needs above what was already allocated, including its output edge list,
and covers both PyTorch-managed allocations and the internal workspace of \texttt{libFRNN}.

\begin{figure}
    \centering
    \includegraphics[width=0.45\textwidth]{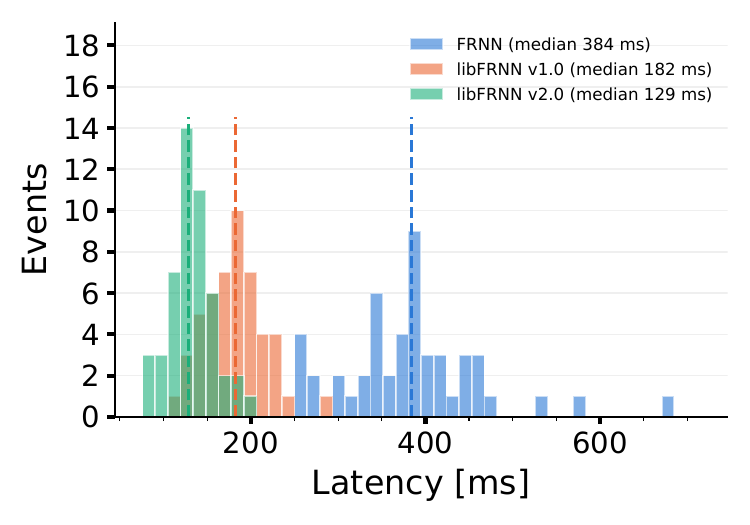}
    \includegraphics[width=0.45\textwidth]{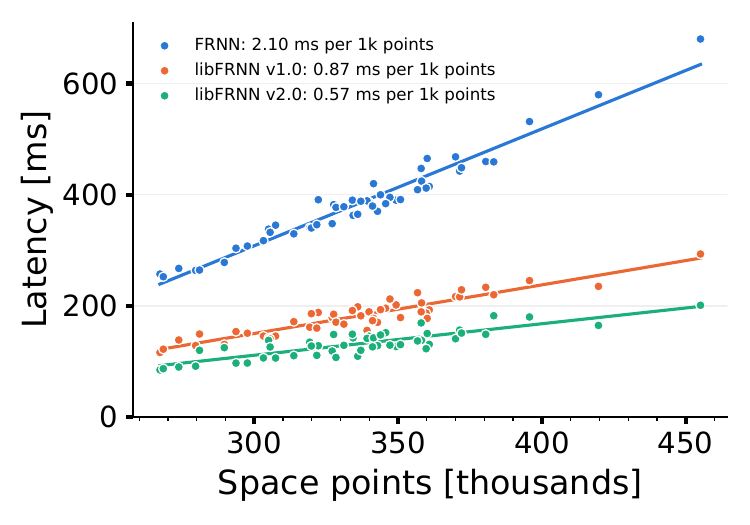}
    \caption{Edge-construction latency of the original FRNN, \texttt{libFRNN} v1.0, and \texttt{libFRNN} v2.0
    on simulated ITk events: distribution over events (left) and latency as a function of the number of space points (right).}
    \label{fig:latency_cmp}
\end{figure}

Figure~\ref{fig:latency_cmp} compares their latency distributions on the ITk
events and shows latency as a function of input size.
The median edge-construction latency fell from 384~ms with the original FRNN to 182~ms with v1.0 and 129~ms with v2.0,
median per-event speedups of $2.09\times$ (range $1.77$--$2.62\times$) and $2.98\times$ (range $2.21$--$3.52\times$).
Version 2.0 was faster than v1.0 on every event and cut the median latency by a further 28\%.
A re-measurement of all 50 events through the same entry point on an A100-SXM4-40GB gave medians of 122.9~ms (interquartile range, IQR,
110.6--136.0~ms) for v2.0 and 384.4~ms (337.2--414.4~ms) for the original FRNN, a per-event speedup of $3.01\times$
(IQR 2.87--3.20).  In the same session, v2.0 with the rotation disabled took 172.5~ms, as fast as v1.0 (170.7~ms):
on these events the gain of v2.0 over v1.0 comes from the PCA-selected grid axes.

Over the range of these events (267,000 to 455,000 space points), latency grows approximately linearly with the number of space points:
by 2.10~ms per thousand points for the original FRNN, 0.87~ms for v1.0, and 0.57~ms for v2.0.
The advantage therefore widens with event size within this range; that it keeps widening at higher pile-up is an extrapolation.
On the largest event (455,000 space points),
v2.0 built the graph in 201~ms, compared with 680~ms for the original FRNN, a $3.4\times$ speedup.
We re-measured peak GPU memory for all three libraries in one session with the same method.  The median over the 50 events
is 5.4~GB for the original FRNN and 3.0~GB for both v1.0 and v2.0, a reduction of 44\%; the v1.0 Triton session gave
the same ratio (5.2 against 2.8~GB).  The peak of \texttt{libFRNN} is dominated by its selection workspace
(Section~\ref{sec:differences}).

Production pipelines that keep data on the GPU can also use the
device-resident entry point, which keeps a preallocated workspace and leaves
inputs and outputs on the GPU.  In this best case, on the single 12D development event, it built
the graph in 80.9~ms, $3.04\times$ faster than the 245.9~ms of a raw call of the original
FRNN without its conversion to edges.  This FRNN latency is lower than the ITk median mainly because the
development event is smaller (271,663 points) and the conversion is excluded.

\subsection{Synthetic scaling study}
\label{sec:scaling}

The ITk events probe one type of realistic application.
To complement them, we ran
a controlled sweep on synthetic inputs that vary the number of points $N$
from 1,000 to 1,000,000 and the dimensions $D$ of ${3, 4, 12, 24}$.
It was measured on an A100-SXM4-40GB and compares the same three implementations as in Section~\ref{sec:itk-results}.
All three receive identical synthetic inputs for each $(N,D)$ configuration.
The input data are generated from correlated
multivariate Gaussians fitted to the mean and full $12\times12$ covariance of
the real 12D embedding (largest off-diagonal correlation approximately 0.37),
so the cross-axis structure that the rotation exploits is present.  The
Gaussian model reproduces the second-order statistics of the embedding but not
its clustered, track-like structure; absolute latencies are therefore higher
than on real events, and the synthetic scans should be read for trends.  For
$D\leq12$ the leading $D\times D$ covariance block is used, and for $D>12$
independent axes continuing the eigenvalue tail are appended.  For each
$(N,D)$ configuration, the radius is calibrated on 4096 sampled queries to a
mean degree of 32 and is shared by all three implementations, with $K=1000$.
Both \texttt{libFRNN} releases are called through the PyTorch adapter, which
allocates a fresh workspace on each call, and the original FRNN timing includes
the conversion of its padded neighbor lists to edges, as in
Section~\ref{sec:itk-results}.  Latencies are wall-clock medians of 21 calls
bracketed by device synchronization, after one warm-up call (3 calls above
1.5~s and 1 above 15~s).
Automatic algorithm dispatch is enabled in all runs; it selected the grid
throughout (Section~\ref{sec:differences}).
At $D=3$ and 4, PCA is inactive, so the advantage of v2.0 over v1.0 comes from
kernel optimizations rather than the rotation.  These include
removing the per-query heap sort, using read-only cached loads for the
structure-of-arrays coordinates, caching grid parameters in registers, and
adding pointer aliasing qualifiers.

\begin{figure}[htbp]
\centering
\includegraphics[width=0.48\linewidth]{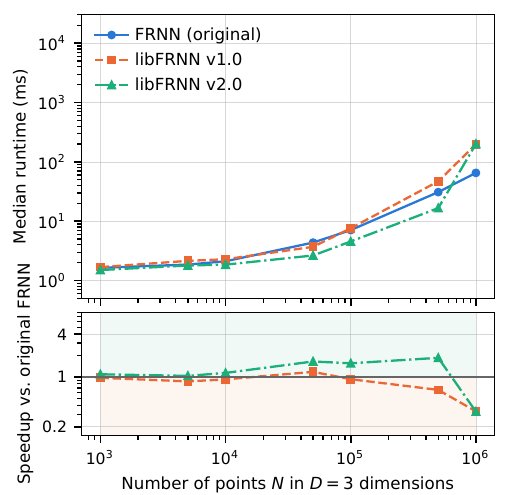}\hfill
\includegraphics[width=0.48\linewidth]{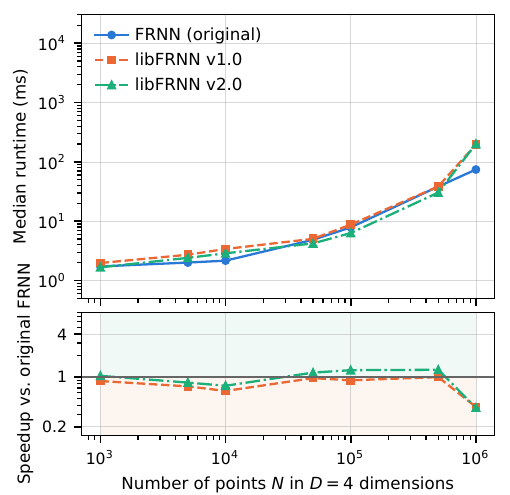}
\includegraphics[width=0.48\linewidth]{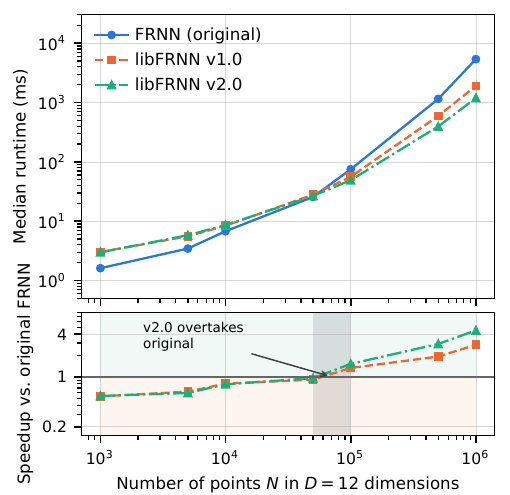}\hfill
\includegraphics[width=0.48\linewidth]{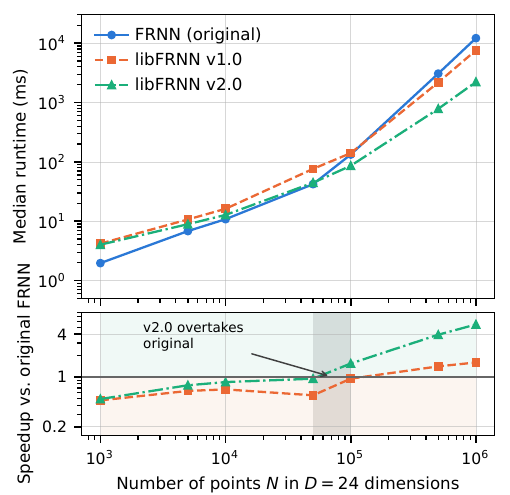}
\caption{Synthetic scaling on the A100-SXM4-40GB at $D=3$, $D=4$, $D=12$, and $D=24$.
Inputs are identical for the three implementations at each $N$.  Speedup is
the original FRNN runtime divided by the indicated \texttt{libFRNN} runtime;
values above one mean \texttt{libFRNN} is faster.  Shading marks
the measured interval containing the v2.0--original FRNN crossover at $D=12$
and 24; its exact location was not measured.  At $D\leq4$
and $N=10^6$ the \texttt{libFRNN} latency is dominated by the per-call
allocation of its selection workspace (see text).\label{fig:scaling-pca}}
\end{figure}

\paragraph{Results.}
At $D=3$ and $D=4$, where PCA is inactive, v2.0 is 1.1--2.8$\times$ faster
than v1.0 for $N\leq5\times10^5$ (Fig.~\ref{fig:scaling-pca}).  At $D=3$ it is
also 1.0--1.9$\times$ faster than the original FRNN up to $N=5\times10^5$; at
$D=4$ it is faster at $N=10^3$ and from $5\times10^4$ to $5\times10^5$, and
slower in between.  At $N=10^6$, both \texttt{libFRNN} releases are about
$3\times$ slower than the original FRNN at $D=3$ and 4.  This is not the
search: the adapter allocates and frees the 8~GB selection workspace
($Q\cdot K\cdot8$~bytes, Section~\ref{sec:differences}) on every call, and with
the CUDA driver used here one \texttt{cudaMalloc}/\texttt{cudaFree} pair of
that size took between 8 and 450~ms, against 30--60~ms for the search itself
in the calls where the allocation was fast.  The reusable workspace of the
native entry points avoids this cost.  At $D=12$ and 24, the latency of
\texttt{libFRNN} grows more slowly with $N$, so at $N=10^6$ v2.0 is
4.5--5.5$\times$ faster than the original FRNN and 1.6--3.4$\times$ faster
than v1.0.  For $N\leq5\times10^4$, setup costs dominate and v2.0 is slower
than the original FRNN, with the crossover between $N=5\times10^4$ and $10^5$.

\subsection{Rotation ablation, further baselines, and control inputs}
\label{sec:baselines}

We extended the synthetic study with the same method and inputs in one further
session on an A100-SXM4-40GB, with medians of 7 calls; on the inputs shared with
Tables~\ref{tab:scaling-d12} and~\ref{tab:scaling-d24} the two sessions agree
to within 5\% for v2.0.  We added
\texttt{radius\_graph} from PyTorch Geometric~\cite{fey2019pyg}
(\texttt{torch\_cluster} 1.6.3), whose cap keeps the first neighbors found
rather than the nearest, and a tiled brute force that computes
$\lVert q\rVert^2+\lVert p\rVert^2-2q\cdot p$ with one matrix multiplication per
tile and selects the top $K$ only for rows above the cap.  The brute force is
not bit-exact, and its edge counts differ from the exact ones by about
$10^{-5}$ relative.  We also added a 32-dimensional ITk-like input, the largest
dimension \texttt{libFRNN} supports, and two controls on which PCA cannot help:
an isotropic standard Gaussian and a uniform hypercube.  The
\texttt{pytorch3d} \texttt{ball\_query} operator and RTNN were not included,
because the former caps by $k$-nearest neighbors and the latter is limited to
three dimensions.

\begin{table}[htbp]
\centering
\caption{Median latencies in milliseconds (A100-SXM4-40GB, mean degree 32,
$K=1000$).  ``PCA off'' is v2.0 with an identity rotation.  ``Real'' is one ITk
event with the radius tuned to degree 32.}
\label{tab:baselines}
\begin{tabular}{lrrrrrrr}
\toprule
Input & $N$ & v1.0 & PCA off & v2.0 & FRNN & PyG & GEMM \\
\midrule
ITk-like, $D=12$   & $10^3$         & 3.74 & 3.13 & 3.14 & 1.80 & 1.24 & \textbf{0.32} \\
                   & $10^4$         & 8.27 & 8.48 & 8.53 & 6.94 & 10.1 & \textbf{4.18} \\
                   & $5\times10^4$  & 28.0 & 29.3 & 26.8 & \textbf{25.9} & 49.2 & 94.0 \\
                   & $10^5$         & 56.4 & 56.9 & \textbf{48.9} & 75.9 & 154 & 376 \\
                   & $5\times10^5$  & 605 & 616 & \textbf{384} & 1154 & 3432 & 9474 \\
                   & $10^6$         & 1914 & 1962 & \textbf{1203} & 5344 & 13258 & 38427 \\
ITk-like, $D=24$   & $10^3$         & 4.21 & 3.91 & 3.95 & 2.08 & 2.56 & \textbf{0.33} \\
                   & $10^5$         & 139 & 96.7 & \textbf{86.2} & 134 & 538 & 378 \\
                   & $5\times10^5$  & 2172 & 1081 & \textbf{753} & 3059 & 33707 & 9572 \\
                   & $10^6$         & 7621 & 3294 & \textbf{2202} & 12132 & 167337 & 38926 \\
ITk-like, $D=32$   & $10^5$         & 237 & \textbf{124} & 126 & 177 & 2438 & 379 \\
                   & $5\times10^5$  & 3070 & 1542 & \textbf{1142} & 4188 & 80988 & 9633 \\
Real ITk, $D=12$   & 337,066        & 160 & 162 & \textbf{108} & 390 & 1598 & 4295 \\
\midrule
Isotropic, $D=12$  & $10^5$         & \textbf{64.2} & 65.7 & 72.1 & 93.1 & 154 & 376 \\
                   & $10^6$         & \textbf{2416} & 2470 & 2556 & 5735 & 13350 & 38533 \\
Isotropic, $D=24$  & $10^5$         & 468 & 263 & 275 & \textbf{229} & 538 & 602 \\
                   & $5\times10^5$  & 13348 & 3398 & \textbf{3253} & 4554 & 44275 & 13555 \\
                   & $10^6$         & 55857 & 11501 & \textbf{11311} & 19837 & 168139 & 51995 \\
Uniform, $D=12$    & $5\times10^5$  & \textbf{749} & 754 & 795 & 1317 & 3431 & 9477 \\
Uniform, $D=24$    & $10^5$         & 417 & \textbf{162} & 206 & 190 & 538 & 377 \\
                   & $5\times10^5$  & 13551 & \textbf{2896} & 3106 & 3800 & 44448 & 9525 \\
\bottomrule
\end{tabular}
\end{table}

\paragraph{Rotation ablation.}
With the rotation disabled, v2.0 is within 3\% of v1.0 on the ITk-like inputs
at $D=12$ in Table~\ref{tab:baselines}, and the rotation makes it
1.6$\times$ faster at $N\geq5\times10^5$; at this dimension the gain of v2.0
over v1.0 therefore comes from the PCA-selected grid axes.  At $D=24$ and 32 the
rotation gains 1.3--1.5$\times$ at $N\geq5\times10^5$, and the
dimension-padded kernels make v2.0 a further 1.4--2.3$\times$ faster than v1.0
even with the rotation off.  At $N=10^3$ the rotation is skipped, and v2.0
and its rotation-off variant have the same latency.

\paragraph{Baselines.}
\texttt{libFRNN} is the fastest method for $N\geq10^5$ on the ITk-like inputs,
3--76$\times$ faster than PyTorch Geometric and, at $D=32$, $3.7\times$ faster
than the original FRNN at $N=5\times10^5$.  For $N\leq10^4$ the tiled brute
force is the fastest method, 2--12$\times$ faster than \texttt{libFRNN}, with
the crossover between $N=10^4$ and $5\times10^4$.  Forcing \texttt{libFRNN}'s own exact brute-force
kernel, which returns the same edges, is 1.0--1.6$\times$ faster than its grid
for $N\leq10^4$, and at $D\geq24$ also 1.2--2.1$\times$ faster up to
$N=10^5$, where the grid prunes few candidates; the automatic dispatcher does
not yet exploit this.  It is still slower than the tiled brute force at
$N\leq10^4$, because the per-query kernel and the fixed setup cost dominate.

\paragraph{Control inputs.}
On isotropic and uniform data PCA cannot help, and the rotation costs at most
7\% at $N\geq5\times10^5$ and up to 27\% at $N=10^5$.  At $D=12$,
\texttt{libFRNN} is still 1.3--2.2$\times$ faster than the original FRNN.  At
$D=24$, with $r$ about 3.5--3.9 standard deviations, both grids degenerate to
about five cells per axis, and every query visits 97--100\% of the points with
either library, so the search is effectively brute force for both and its
latency is set by the cost per candidate.  \texttt{libFRNN} is then
1.2--1.8$\times$ faster than the original FRNN at $N\geq5\times10^5$ and up to
1.2$\times$ slower at $N=10^5$.  The rotation itself pays off only when the
variance fraction of the top four principal components is well above $4/D$.

\begin{table}[htbp]
\centering
\caption{Scan over the mean degree at $K=1000$: one real ITk event
($N=337{,}066$, $D=12$) with the radius tuned to each degree, and the
ITk-like Gaussian at $N=5\times10^5$, $D=12$.}
\label{tab:degree}
\begin{tabular}{lrrrrrrr}
\toprule
Mean degree & 8 & 16 & 32 & 64 & 128 & 256 & 512 \\
\midrule
Real event: v2.0 (ms)        & 36.5 & 63.4 & 108 & 185 & 262 & 382 & 543 \\
Real event: FRNN/v2.0        & 4.6 & 4.0 & 3.6 & 2.4 & 2.3 & 1.7 & 1.4 \\
Real event: PCA off/v2.0     & 1.20 & 1.40 & 1.51 & 1.39 & 1.35 & 1.32 & 1.33 \\
Gaussian: FRNN/v2.0          & 3.6 & 3.3 & 3.0 & 2.7 & 2.5 & 2.3 & 1.9 \\
Gaussian: PCA off/v2.0       & 1.64 & 1.61 & 1.60 & 1.57 & 1.51 & 1.48 & 1.36 \\
\bottomrule
\end{tabular}
\end{table}

\paragraph{Neighbor count.}
Table~\ref{tab:degree} shows that the advantage over the original FRNN shrinks
as the actual degree grows, from $4.6\times$ at degree 8 to $1.4\times$ at
degree 512 on the real event, while the gain from the rotation stays between
1.2 and 1.5$\times$ on the real event and 1.4 and 1.6$\times$ on the Gaussian.
\texttt{libFRNN} gains most with a large cap $K$ and a moderate
actual degree, where the original FRNN pays for its dense $[N,K]$ outputs and
their conversion to edges.

\paragraph{Exactness on synthetic inputs.}
Every \texttt{libFRNN} configuration (v1.0, v2.0 with and without the rotation,
and v2.0 with forced brute force or grid) returned the identical edge set on all
43 synthetic inputs.  These sets differ from those of the original
FRNN only on rows truncated at $K$.  On 20 truncated rows checked against
brute force, \texttt{libFRNN} returned exactly the 999 nearest neighbors in all
20 cases and the original FRNN in none: its capped selection is not
nearest-$K$.  At $r=0.12$ essentially no ITk query reaches the cap, which is why
the ITk graphs agree exactly.

\section{Conclusion}
\label{sec:conclusion}

We presented \texttt{libFRNN}, an exact, standalone C++/CUDA library for
fixed-radius nearest-neighbor search on point clouds with ten to thirty
dimensions and a large neighbor cap.  It keeps the uniform grid of the original PyTorch FRNN
but changes how the grid is built and searched.  The largest gain comes from
the PCA-selected grid axes: removing them makes v2.0 $1.43\times$ slower on the
ITk events.  Early rejection by dimension reordering adds a further
$1.21\times$, and zero-padding the input to a multiple of four gives every
dimension above four a specialized kernel; the structure-of-arrays layout and hybrid insertion/heap
selection helped when introduced but are neutral in the final configuration.
A compact, exactly allocated edge list reduces memory use.  Because
distances are evaluated in the original coordinates and the cell pruning is
widened by a bound on the roundoff of the rotation, the output graph is
unchanged.

On 50 simulated ATLAS ITk events, \texttt{libFRNN} reproduced the edge sets of
the original FRNN exactly and reduced the median edge-construction latency from
384~ms to 129~ms, a $2.98\times$ speedup, and $3.4\times$ on the largest event.
Peak GPU memory fell from 5.4~GB to 3.0~GB.  Latency grows more slowly with
the number of space points than for the original FRNN over the measured range,
so the advantage is expected to widen for the larger events at higher pile-up.  When data stay on the GPU,
the device-resident entry point with a reusable workspace can be used instead.

The synthetic scaling study confirms that the gains are workload dependent.  At
$D=12$ and 24 with $K=1000$, \texttt{libFRNN} v2.0 is 4.5$\times$ and
5.5$\times$ faster than the original FRNN at $N=10^6$, and 1.6$\times$ and
3.4$\times$ faster than v1.0, with the gain growing with $N$; below about
$N=5\times10^4$ setup costs dominate and the original FRNN is faster.  Where PCA
is inactive, v2.0 is 1.1--2.8$\times$ faster than v1.0 at $D=3$ and 4 up to
$N=5\times10^5$, and at $D=3$ also faster than the original FRNN.

The method has clear limits.  For $N\lesssim10^4$ a tiled brute force is
faster than every grid method tested, by up to $12\times$.  On isotropic or
uniform data, where no four directions dominate, the rotation does not help, and
at $D=24$ \texttt{libFRNN} is up to $1.2\times$ slower than the original FRNN at
$N=10^5$, although 1.2--1.8$\times$ faster at larger $N$.  The advantage shrinks
as the actual neighbor count grows, to $1.4\times$ at a mean degree of 512.  The
dense selection workspace grows as $NK$, and when it is allocated on every
call, as in the PyTorch adapter, its allocation can dominate the latency at low
dimension and $N=10^6$.  The library supports $D\leq32$, and all measurements
were made on a single GPU type, the NVIDIA A100.

Better load balancing across queries with very different neighbor counts,
a calibrated dispatch to brute force at small $N$ and at high dimension, chunking
and reuse of the selection workspace, and data-adaptive grid constructions beyond linear
projections may give further gains.  Because graph construction is on the critical path of GNN-based
tracking, \texttt{libFRNN} can replace the original library in these pipelines
and directly reduce the latency and memory cost of reconstruction.

\IfFileExists{SciPost_bibstyle.bst}{\bibliographystyle{SciPost_bibstyle}}{\bibliographystyle{unsrt}}
\bibliography{references}

\appendix
\section{Synthetic scaling tables}
\label{app:scaling}

This appendix lists the median latencies behind the synthetic scaling study of Section~\ref{sec:scaling}.

\begin{table}[htbp]
\centering
\caption{Synthetic scaling at $D=3$ on the A100-SXM4-40GB.  Latencies are
medians in milliseconds.  The last two columns give the speedups plotted in
Figure~\ref{fig:scaling-pca}; values above one indicate that v2.0 is faster.}
\label{tab:scaling-d3}
\begin{tabular}{rrrrrr}
\toprule
$N$ & FRNN & v1.0 & v2.0 & FRNN/v2.0 & v1.0/v2.0 \\
\midrule
    1,000 & 1.64 & 1.69 & 1.50 & $1.09\times$ & $1.12\times$ \\
    5,000 & 1.86 & 2.15 & 1.80 & $1.04\times$ & $1.20\times$ \\
   10,000 & 2.12 & 2.29 & 1.86 & $1.14\times$ & $1.23\times$ \\
   50,000 & 4.37 & 3.71 & 2.65 & $1.65\times$ & $1.40\times$ \\
  100,000 & 7.09 & 7.63 & 4.56 & $1.56\times$ & $1.67\times$ \\
  500,000 & 31.0 & 47.0 & 16.7 & $1.86\times$ & $2.82\times$ \\
1,000,000 & 65.3 & 198 & 200 & $0.33\times$ & $0.99\times$ \\
\bottomrule
\end{tabular}
\end{table}

\begin{table}[htbp]
\centering
\caption{Synthetic scaling at $D=4$ on the A100-SXM4-40GB.  Columns and conditions are
as in Table~\ref{tab:scaling-d3}.}
\label{tab:scaling-d4}
\begin{tabular}{rrrrrr}
\toprule
$N$ & FRNN & v1.0 & v2.0 & FRNN/v2.0 & v1.0/v2.0 \\
\midrule
    1,000 & 1.74 & 1.98 & 1.67 & $1.04\times$ & $1.18\times$ \\
    5,000 & 2.01 & 2.73 & 2.42 & $0.83\times$ & $1.13\times$ \\
   10,000 & 2.17 & 3.41 & 2.88 & $0.75\times$ & $1.18\times$ \\
   50,000 & 4.88 & 5.06 & 4.24 & $1.15\times$ & $1.19\times$ \\
  100,000 & 7.88 & 8.78 & 6.33 & $1.25\times$ & $1.39\times$ \\
  500,000 & 38.4 & 38.5 & 30.4 & $1.26\times$ & $1.27\times$ \\
1,000,000 & 74.4 & 196 & 200 & $0.37\times$ & $0.98\times$ \\
\bottomrule
\end{tabular}
\end{table}

\clearpage

\begin{table}[htbp]
\centering
\caption{Synthetic scaling at $D=12$ on the A100-SXM4-40GB.  Columns and conditions are
as in Table~\ref{tab:scaling-d3}.}
\label{tab:scaling-d12}
\begin{tabular}{rrrrrr}
\toprule
$N$ & FRNN & v1.0 & v2.0 & FRNN/v2.0 & v1.0/v2.0 \\
\midrule
    1,000 & 1.62 & 3.03 & 2.99 & $0.54\times$ & $1.01\times$ \\
    5,000 & 3.47 & 5.57 & 5.82 & $0.60\times$ & $0.96\times$ \\
   10,000 & 6.79 & 8.41 & 8.61 & $0.79\times$ & $0.98\times$ \\
   50,000 & 25.7 & 28.0 & 26.7 & $0.96\times$ & $1.05\times$ \\
  100,000 & 75.0 & 56.1 & 49.2 & $1.53\times$ & $1.14\times$ \\
  500,000 & 1150 & 594 & 395 & $2.91\times$ & $1.50\times$ \\
1,000,000 & 5380 & 1903 & 1193 & $4.51\times$ & $1.59\times$ \\
\bottomrule
\end{tabular}
\end{table}

\begin{table}[htbp]
\centering
\caption{Synthetic scaling at $D=24$ on the A100-SXM4-40GB.  Columns and conditions are
as in Table~\ref{tab:scaling-d3}.}
\label{tab:scaling-d24}
\begin{tabular}{rrrrrr}
\toprule
$N$ & FRNN & v1.0 & v2.0 & FRNN/v2.0 & v1.0/v2.0 \\
\midrule
    1,000 & 1.97 & 4.20 & 4.03 & $0.49\times$ & $1.04\times$ \\
    5,000 & 6.82 & 10.7 & 8.92 & $0.76\times$ & $1.20\times$ \\
   10,000 & 10.8 & 16.2 & 12.8 & $0.85\times$ & $1.27\times$ \\
   50,000 & 42.1 & 76.2 & 44.5 & $0.95\times$ & $1.71\times$ \\
  100,000 & 133 & 140 & 86.0 & $1.55\times$ & $1.63\times$ \\
  500,000 & 3071 & 2181 & 783 & $3.92\times$ & $2.79\times$ \\
1,000,000 & 12134 & 7590 & 2220 & $5.47\times$ & $3.42\times$ \\
\bottomrule
\end{tabular}
\end{table}

\end{document}